\pdfoutput=1
\documentclass[11pt]{article}
\usepackage[preprint]{acl}
\usepackage[T1]{fontenc}
\usepackage[utf8]{inputenc}
\usepackage{amsmath,booktabs,tabularx,graphicx}
\usepackage{newtxtext,newtxmath}
\usepackage{microtype,inconsolata}
\usepackage{tikz}
\usetikzlibrary{arrows.meta}
\usepackage{fvextra}
\usepackage{etoolbox}
\appto\UrlBreaks{\do\_\do\-}
\patchcmd{\thebibliography}{\setlength{\itemindent}{-\parindent}}{\setlength{\itemindent}{-\parindent}\setlength{\itemsep}{0.5pt}\setlength{\parsep}{0pt}}{}{}
\title{Beyond Complex Agents:\texorpdfstring{\\}{}
A Simple Premise Check for Hallucination-Aware VQA}
\author{Michael Diskin\\
Honest Priors Labs\\
\texttt{michael.s.diskin@gmail.com}
\And
Artem Shelmanov\\
MBZUAI\\
\texttt{artem.shelmanov@mbzuai.ac.ae}}
\makeatletter
\ifacl@finalcopy
  \hypersetup{pdftitle={\@title},pdfauthor={Michael Diskin and Artem Shelmanov}}
  \newcommand{\codeavailability}{Code and predictions: \url{https://github.com/yhn112/vistaqa-premise-check}.}
\else
  \newcommand{\codeavailability}{Code and predictions will be released upon publication.}
\fi
\makeatother
\begin{document}
\maketitle
\begin{abstract}
Do more complex agentic workflows reduce hallucinations in visual question answering?
This paper examines the question in grounded VQA,
where a system must pair each textual answer with pixel-level visual evidence
while rejecting questions built on false premises.
The baseline checks premises while answering.
A separate check asks the same vision-language model (VLM) to list the question's presuppositions
and verify them against the image without seeing its initial answer or masks.
Whenever a premise clearly fails, the system states what is missing and discards all masks.
On VistaQA, this veto-only check improves the joint answer-and-mask score (GROVE) by 1.55--1.94 points across three paired runs.
The resulting system reached 75.29 GROVE and placed second among 12 teams in the VistaQA Zero-Shot Grounding Challenge
at the NeurIPS 2026 VLM4RWD workshop.
On the development set, multi-agent review and repair degrades performance,
while re-localization, point prompts and multi-run selection yield no clear gains.
With revised prompts on VistaQA, premise verification removes spurious masks in nearly half the cases where the baseline missed a false premise
while rejecting only one in forty answerable questions,
raising the mask score by over two points without refining \mbox{a single mask}.
\end{abstract}

\suppressfloats[t]
\begin{figure}[t]
\centering
\definecolor{tabletop}{HTML}{F4F1EA}
\definecolor{ceramic}{HTML}{CA3029}
\definecolor{steel}{HTML}{65747E}
\definecolor{outline}{HTML}{008FA3}
\small\emph{What color is the cup to the left of the knife?}\par
\vspace{4pt}
\begin{tikzpicture}[x=1pt,y=1pt]
  \foreach \offset in {0,111}{
    \begin{scope}[xshift=\offset pt]
      \fill[tabletop] (0,0) rectangle (104,69);
      \begin{scope}[shift={(40,35)}]
        \fill[black,opacity=.1] (1.5,-2) circle (19.5);
        \foreach \ink/\thickness in {outline/7.5,white/5.2,ceramic/3.7}{
          \draw[\ink,line width=\thickness pt] (-16,5.5) -- (-22,5.5)
            arc[start angle=90,end angle=270,radius=5.5] -- (-16,-5.5);
        }
        \draw[outline,line width=1.2pt] (-19.4,-6.25) arc[start angle=198,end angle=522,radius=20.4];
        \fill[white] (0,0) circle (19.7);
        \fill[ceramic] (0,0) circle (19);
        \draw[ceramic!55!black,line width=.7pt] (0,0) circle (18.6);
        \fill[ceramic!68!black] (0,0) circle (13.8);
        \fill[brown!55!black] (0,-.6) circle (12.5);
        \draw[white,opacity=.6,line cap=round,line width=1.2pt] (114:16.6) arc (114:156:16.6);
        \draw[white,opacity=.32,line cap=round] (-66:10.5) arc (-66:3:10.5);
      \end{scope}
    \end{scope}
  }
  \begin{scope}[shift={(80,34)},rotate=-7]
    \draw[steel,fill=steel!20,line width=.6pt] (-2,-2) -- (-2,27)
      .. controls (5,24) and (6,15) .. (5,3) -- (2,3) -- (2,-2) -- cycle;
    \draw[white,line width=1.2pt] (3.6,5) .. controls (4,14) and (3,21) .. (-.6,24);
    \fill[steel!38!black,rounded corners=1.7pt] (-3,-26) rectangle (3,0);
    \foreach \y in {-6,-20} \fill[white!75!steel] (0,\y) circle (.85);
  \end{scope}
  \foreach \x/\answer/\action in {52/Red./Keep the mask.,163/There is no knife./Return no masks.}{
    \node[font=\small\bfseries] at (\x,-9) {\answer};
    \node[font=\footnotesize] at (\x,-20) {\action};
  }
\end{tikzpicture}
\caption{Suppose a model predicts \emph{red} and the outlined cup mask in both scenes.
The required output changes when the knife disappears.}
\label{teaser}
\end{figure}
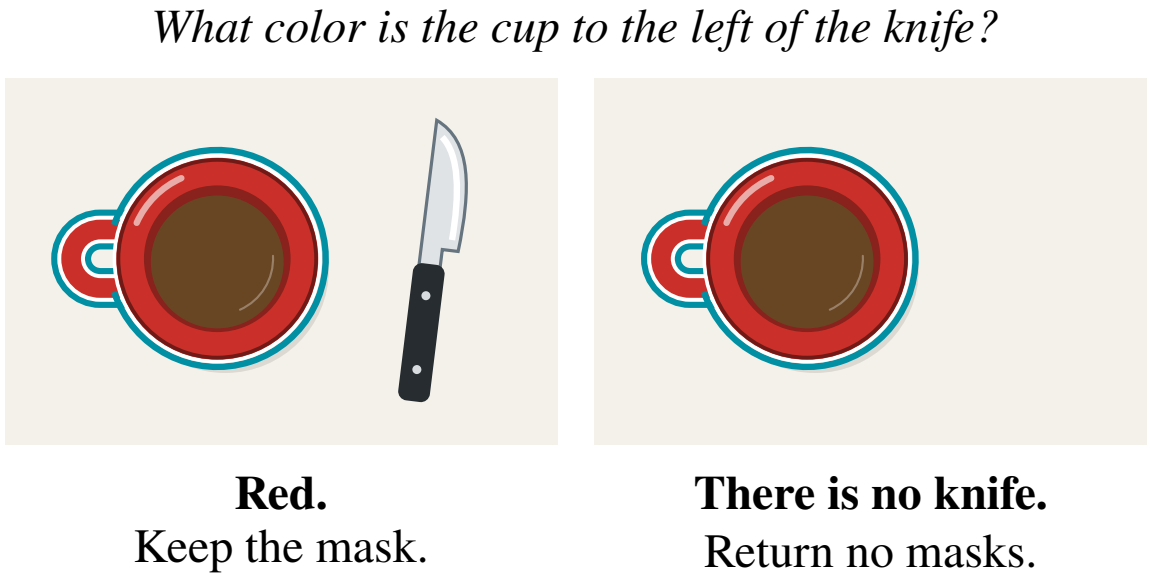

\section{Introduction}\label{intro}

The knife in Figure~\ref{teaser} never belongs in the evidence mask.
Yet removing the knife from the scene invalidates both the answer and a perfectly accurate mask of the cup.
On VistaQA~\citep{vistaqa}, 314 of 1157 questions rest on a false premise.
A vision-language model (VLM) that overlooks one can lose credit for both its answer and its masks,
and a mistaken refusal on an answerable question risks the same loss.

\begin{figure*}[t]
\centering
\resizebox{\linewidth}{!}{%
\begin{tikzpicture}[
  stage/.style={draw=black!65,rounded corners=2pt,align=center,
    font=\small,inner sep=4pt,minimum height=14.5mm,fill=black!3},
  model/.style={stage,fill=blue!6},
  flow/.style={-{Stealth[length=1.7mm]},semithick},
  ctrl/.style={-{Stealth[length=1.7mm]},semithick,dashed,black!65},
  lbl/.style={font=\footnotesize,align=center}]
\node[stage,text width=1.65cm] (input) at (0,0) {image\\+ question};
\node[model,text width=4.05cm] (vlm) at (4.15,0) {\textbf{VLM} {\footnotesize(with crop)}\\Check premises, answer\\and locate evidence};
\node[stage,fill=orange!10,text width=4.15cm] (sam) at (9.80,0) {\textbf{SAM 3}\\One mask per box};
\node[stage,text width=3.95cm] (base) at (15.85,0) {\textbf{Baseline}\\Answer and masks\\(or initial refusal)};
\node[model,text width=4.05cm] (list) at (4.15,-3.35) {\textbf{Extract premises}\\List visual claims implied\\by the question};
\node[model,text width=4.15cm] (check) at (9.80,-3.35) {\textbf{Check the image} {\footnotesize(with crop)}\\Assign \emph{holds}/\emph{fails}/\emph{unclear};\\on \emph{fails}, state what is missing};
\node[stage,text width=3.95cm] (full) at (15.85,-3.35) {\textbf{Decision}\\Any \emph{fails}: absence answer,\\no masks; else keep baseline};
\draw[dashed,rounded corners=2pt,black!65] (1.88,-2.00) rectangle (12.14,-4.26);
\node[anchor=north west,font=\footnotesize\itshape,black!75] at (2.02,-2.07) {Same VLM, no access to the baseline answer, boxes or masks};
\draw[flow] (input)--(vlm);
\draw[flow] (vlm)--node[above,lbl]{boxes}node[below,font=\scriptsize,black!70]{(if present)}(sam);
\draw[flow] (sam)--node[above,lbl]{masks}(base);
\draw[flow] (base)--node[right,lbl,pos=.62]{baseline\\prediction}(full);
\draw[ctrl] (15.85,-1.35) -| node[pos=.25,above,lbl,black!75]{trigger only if baseline reports target present} (7.01,-2.00);
\fill[black!65] (15.85,-1.35) circle (1.3pt);
\draw[flow] (input.south) |- node[pos=.76,above,lbl]{question\\only} (list.west);
\draw[flow] (0,-3.35) |- node[pos=.74,above,lbl]{image + question} (9.80,-4.78) -- (check.south);
\draw[flow] (list)--node[above,lbl]{claims}(check);
\draw[flow] (check)--node[above,lbl,pos=.56]{verdicts}node[below,font=\scriptsize,align=center,black!70,pos=.56]{(+ absence\\answer)}(full);
\end{tikzpicture}}
\caption{The baseline (top) checks premises while answering.
Only when it reports that the target is present does the premise check (+ Check, bottom) run,
using the same VLM without access to the baseline prediction.
The verifier assigns \emph{holds}, \emph{fails} or \emph{unclear} to each claim and writes a one-sentence absence answer on \emph{fails};
a deterministic decision rule then either replaces the prediction with that answer and no masks or keeps the baseline untouched.}
\label{system}
\end{figure*}
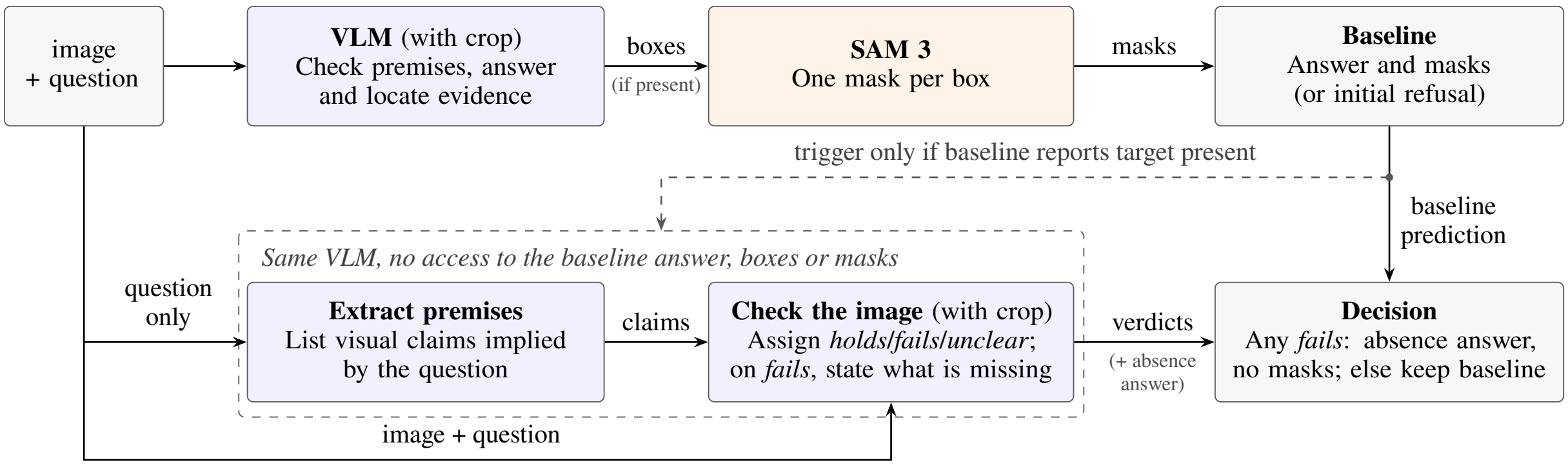

Even when prompted to check premises, a VLM can answer a question whose premise the image contradicts.
To isolate what single-pass answering misses, we add a separate premise check using the same VLM
while holding the baseline answers and masks fixed (Figure~\ref{system}).
As in \citet{ishraq2026grounding}, the verifier never sees the initial prediction,
and it may only veto an answer when a premise clearly fails rather than editing it.
This restriction makes every score change traceable to a specific refusal.

\noindent\textbf{RQ1.} Does a separate premise check improve the joint score for answers and masks?

\noindent\textbf{RQ2.} How often does the check catch a false premise that the baseline missed,
and how often does it reject an answerable question?

\noindent\textbf{RQ3.} Does revising predictions or selecting among runs help after the premise check?

Across all three paired runs on VistaQA, the separate premise check consistently improves the joint answer-and-mask score (GROVE),
whereas heavier review, refinement and selection stages fail to help.
This system (entry YHN112) placed second among 12 teams in the
\href{https://vlm4rwd.github.io/challenges.html}{VistaQA Zero-Shot Grounding Challenge}
at the NeurIPS 2026 VLM4RWD workshop.

\section{Method}\label{method}

\subsection{Grounded VQA}\label{boxes}

Given an image and a question, a grounded VQA system returns a free-form textual answer
together with a set of instance masks supporting that answer.
Under the VistaQA task definition~\citep{vistaqa}, whenever a premise of the question fails for the image,
the system must explain what is missing and return an empty mask set.

The baseline VLM (Figure~\ref{system}, top) can crop and enlarge regions to inspect small or ambiguous details.
When the question holds, it produces a short answer and a tight bounding box for each piece of evidence:
only the selected object for a comparison, and one box per instance for a count.
If the model reports a failed premise or a count of zero, the baseline skips segmentation and returns no masks;
otherwise, SAM~3~\citep{sam3} segments each predicted box independently into one pixel mask per instance.

\subsection{Premise verification}\label{premise}

Premise verification runs only when the baseline reports that the target is present,
using the same VLM without access to the initial answer, boxes or masks (Figure~\ref{system}, bottom).
The verifier cannot reverse an initial refusal.

\paragraph{Extracting premises.}
Given the question alone, without the image, the model lists the visual claims the question presupposes---its
objects, attributes, spatial or other relations and assumed visible text or information.
For Figure~\ref{teaser}, it extracts that a cup and a knife are present and that the cup is to the left of the knife,
leaving out the cup's color because that is the unknown being asked for.

\paragraph{Checking the image.}
Whenever the extracted list is nonempty, a fresh context presents only the image, the question and the claims.
Like the baseline, the verifier may crop and enlarge regions before deciding.
For each claim, it records a brief visual observation and assigns one of three verdicts:
\emph{holds}, \emph{fails} or \emph{unclear}.
A claim receives \emph{fails} only when the image clearly contradicts it;
if occlusion, blur or ambiguity could hide the knife, the verdict remains \emph{unclear}.

\paragraph{Decision.}
If any claim fails, the system replaces the answer with a one-sentence explanation of what is missing and discards all baseline masks.
Otherwise, the baseline answer and every baseline mask remain unchanged.
Neither an \emph{unclear} verdict nor an empty mask from SAM~3 suffices on its own to trigger a refusal.

\subsection{Further verification and refinement}\label{strategies}

We also evaluate three post-verification strategies that differ in what they can change:
jointly revising the answer and masks, refining only the masks, or selecting among independent runs.

\paragraph{Visual review and repair.}
To test whether a richer agentic loop can fix both missed false premises and false refusals,
a three-agent workflow reviews each prediction after the premise check.
A first agent inspects the image without seeing prior outputs,
and a second turns those observations into a fresh answer and bounding boxes segmented by SAM~3.
A third agent views the image, the observations and three anonymized candidates---the new prediction,
the baseline and the post-check prediction---and may select any candidate (including reversing an earlier refusal)
or request a single targeted revision to the observations, answer, boxes or masks.
Whenever the visual evidence remains inconclusive, the workflow keeps the post-check prediction.

\paragraph{Re-localization and mask refinement.}
A second family of interventions holds the post-check answer and presence decision fixed, skipping refusals,
and modifies only how evidence masks are generated.
\emph{Re-localization} asks the VLM to predict fresh bounding boxes for the fixed answer without seeing the original boxes.
\emph{Point prompts} ask the VLM to place up to three positive and three negative points inside each box (original or re-localized)
before segmenting with SAM~3.
Enabling \emph{multiple masks} turns on SAM~3's multimask output and selects the candidate mask with the highest predicted IoU.
We evaluate these steps individually and combined (\emph{all localization steps}).

\paragraph{Multi-run MBR selection.}
Rather than editing a single prediction, minimum Bayes risk (MBR) selection~\citep{suzgun2023mbr}
runs the baseline and premise check twice independently and adds a third run only when the first two disagree
on target presence, answer equivalence (\(a_{12}=0\)) or mask overlap (\(m_{12}<0.9\)).
A text-only agent clusters equivalent answers given the question
(\(a_{ij}=1\) for a confident match between runs \(i\) and \(j\), and \(0\) otherwise),
while \(m_{ij}\) measures pairwise mask overlap using the Hungarian IoU score in Section~\ref{metric}.
Selection keeps the complete prediction maximizing the mean pairwise agreement
\(\sqrt{\max(a_{ij},0.1)\max(m_{ij},0.1)}\) over the other runs \(j\),
breaking ties toward the earliest run and keeping the floor fixed at 0.1 across both evaluation settings.

\section{Experimental Setup}\label{development}

\subsection{Datasets}\label{sets}

\paragraph{VistaQA.}
The primary benchmark is the full 1157-question VistaQA dataset~\citep{vistaqa},
spanning six domains---autonomous vehicles (AV), indoor scenes, outdoor scenes, math, robotics and science---and
six task types: attributes, comparisons, counting, object identification, text recognition (OCR) and spatial relations.
Of these 1157 questions, 314 (27.1\%) contain false premises.

\paragraph{Development set.}
To compare the strategies in Section~\ref{strategies} independently of VistaQA scores,
we built a development set of 923 questions across the same six domains,
including 241 false-premise questions (26.1\%).
Appendix~\ref{devsources} details the data sources and how we screened for image overlap with VistaQA.

Questions combine programmatic templates with items authored by
Claude Opus 5.5~\citep{anthropic2026claudeopus55} agents viewing each image alongside candidate masks
to write short-answer questions with unambiguous visual evidence.
A second independent agent reviewed every agent-written false-premise question,
every count of four or more and at least a quarter of the remaining items.
Some reference masks in science and robotics (DROID) come directly from SAM~3 without manual refinement.

\begin{table*}[t]
\centering\small
\setlength{\tabcolsep}{3pt}
\begin{tabular*}{.48\linewidth}[t]{@{\extracolsep{\fill}}lrrr@{}}
\toprule
\textbf{Prompts} & \textbf{Baseline} & \textbf{+ Check} & \(\boldsymbol{\Delta}\)\\
\midrule
Original, run 1 & 73.74 & 75.29 & \(+1.55\)\\
Original, run 2 & 74.40 & 76.07 & \(+1.68\)\\
Revised & 75.40 & \textbf{77.34} & \(\boldsymbol{+1.94}\)\\
\bottomrule
\end{tabular*}\hfill
\begin{tabular*}{.48\linewidth}[t]{@{\extracolsep{\fill}}lrr@{}}
\toprule
\textbf{Revised prompts} & \textbf{Baseline} & \textbf{+ Check}\\
\midrule
Answer score \(S_a\) & 81.59 & 83.49\\
Mask score \(S_m\) & 77.03 & 79.07\\
\quad False premise (314) & 72.61 & 85.67\\
\quad Answerable (843) & 78.67 & 76.61\\
VLM requests per image & 2.53 & 5.10\\
\bottomrule
\end{tabular*}
\caption{Effect of premise verification on all 1157 VistaQA questions.
Each pair starts from the same answers and masks.
The left panel shows mean GROVE (\(\varepsilon=0.01\)) and the gain computed before rounding
(paired 95\% CI \([+0.80,+3.13]\) for the revised-prompt run).
The right panel breaks down the revised-prompt run.}
\label{results}
\end{table*}

\subsection{Evaluation protocol}\label{metric}

\paragraph{GROVE.}
Following~\citet{vistaqa}, each prediction is scored jointly on its answer and masks.
An LLM judge assigns a binary answer score \(S_a \in \{0,1\}\) given the question,
reference answer, predicted answer, task type and domain.
For the mask score \(S_m\), predicted and reference masks are matched by pairwise intersection over union (IoU)
via the Hungarian algorithm,
and the sum of matched IoUs is divided by the larger of the two mask counts
(\(S_m=1\) if both sets are empty; \(S_m=0\) if exactly one is empty).
The combined score for question \(i\) is
\[
  \mathrm{GROVE}_i =
  \sqrt{\max(S_{a,i},\varepsilon)\,\max(S_{m,i},\varepsilon)},
\]
reported on a 0--100 point scale.
Our paired evaluations follow the official defaults of Qwen2.5-72B-Instruct~\citep{qwen} and \(\varepsilon=0.01\),
and also report \(\varepsilon=0.1\), the floor used in the VistaQA paper and the challenge.

\paragraph{Paired protocol and aggregation.}
To limit variation from sampling and judging,
each paired comparison applies the check to frozen baseline predictions
and reuses judge verdicts whenever outputs remain identical.
VistaQA evaluation comprises two paired runs with the original prompts and a third with revised prompts.
We developed the revised prompts by inspecting a stratified half of VistaQA (579 questions)
and selected them using aggregate scores across all 1157 questions;
Appendix~\ref{promptstudy} separates their effect on the uninspected 578 questions.
Scores average over questions on VistaQA and weight the six domains equally on the development set,
with paired 95\% bootstrap confidence intervals (CIs) from 10,000 within-domain resamples
holding predictions and judge verdicts fixed.

\subsection{Implementation details}\label{implementationdetails}

Every domain uses the same zero-shot stack without fine-tuning:
\texttt{gpt-6.1-sol}~\citep{openai2026gpt61sol} at reasoning effort \texttt{xhigh} for answering, localization and verification,
paired with SAM~3 for segmentation.
Images stay at their original resolution, SAM~3 thresholds mask logits at zero (probability 0.5),
and the judge runs the official VistaQA prompt at temperature zero.
Appendices~\ref{prompts} and~\ref{implementation} provide the full prompts and implementation details.
\codeavailability

\begin{figure*}[t]
\centering
\newcommand{\maskedscene}[4]{%
  \begin{tikzpicture}[x=\linewidth,y=\linewidth,inner sep=0pt,outer sep=0pt]
    \begin{scope}
      \clip (0,0) rectangle (1,-.65);
      \node[anchor=north west] at (#3,#4) {\includegraphics[width=#2\linewidth]{figures/#1}};
      \node[anchor=north west] at (#3,#4) {\includegraphics[width=#2\linewidth]{figures/#1-masks.png}};
    \end{scope}
    \draw[black!15,line width=.4pt] (0,0) rectangle (1,-.65);
  \end{tikzpicture}}
\setlength{\tabcolsep}{8pt}
\footnotesize
\begin{tabularx}{.88\linewidth}{@{}*{2}{>{\raggedright\arraybackslash}X}@{}}
{\small\bfseries (a) Correct refusal} &
{\small\bfseries (b) False refusal}\\[3pt]
\maskedscene{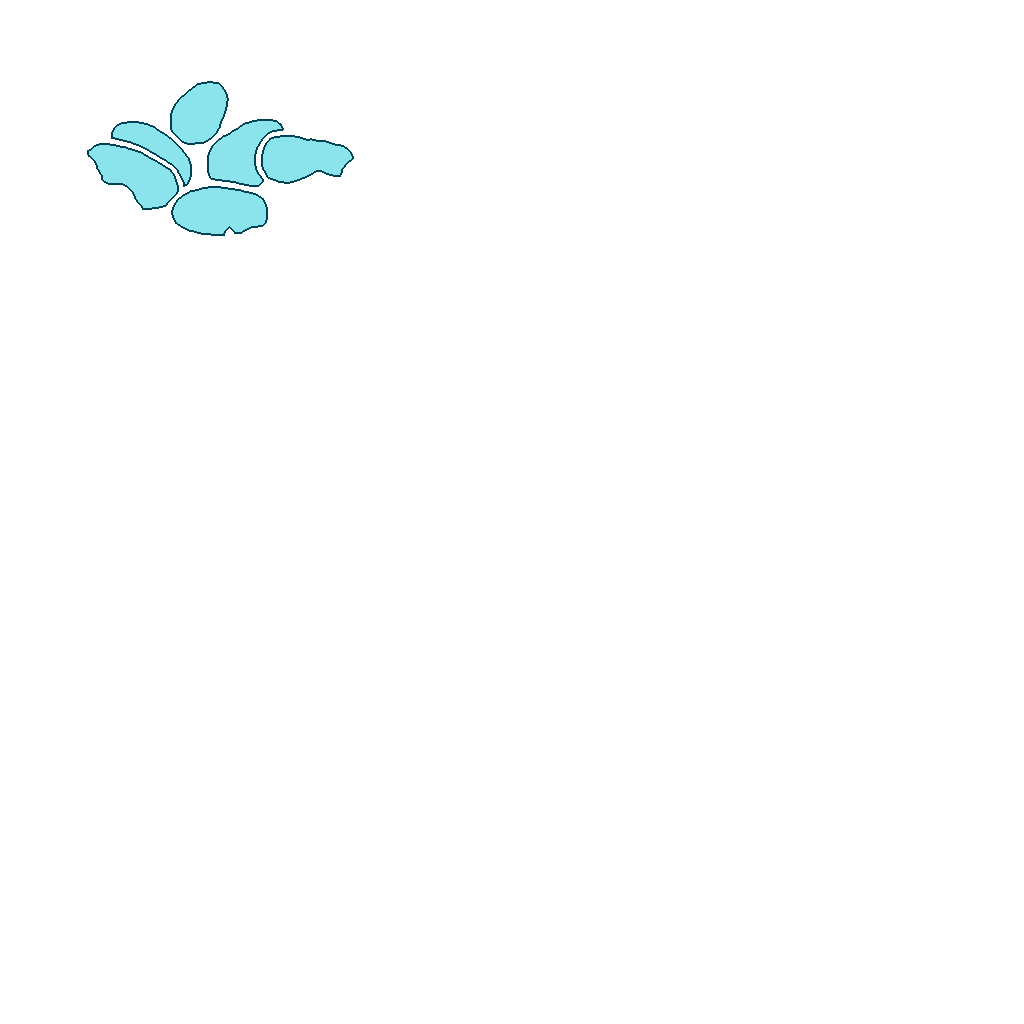}{.63}{.185}{-.01} &
\maskedscene{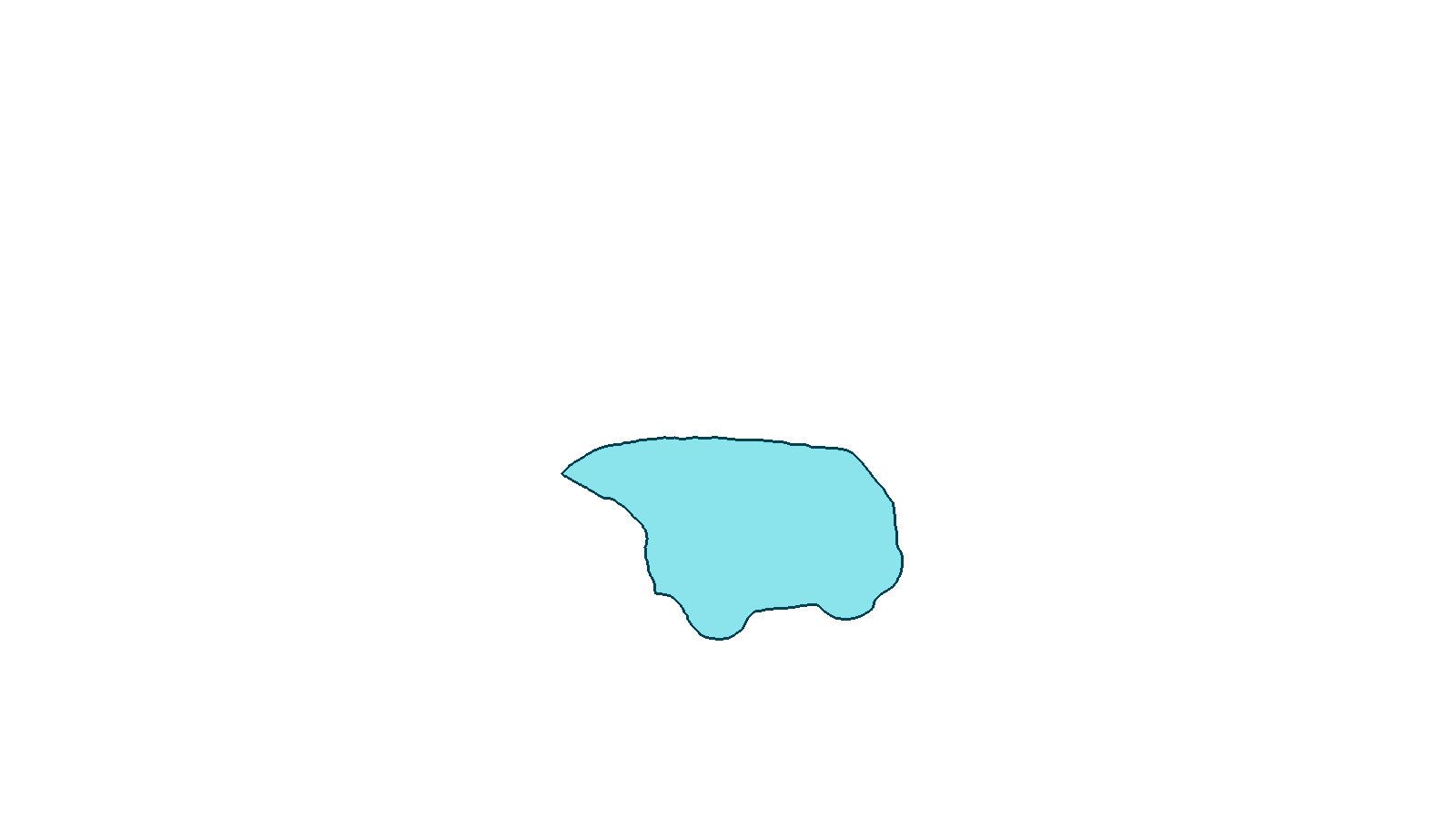}{1.18}{-.03}{0}\\[2pt]
\emph{At stage D, how many lizard eggs are there in the nest?} &
\emph{Which carries less readable promotional text, the nearer sedan or the gray SUV?}\\
\addlinespace[3pt]
\textbf{Baseline}\quad Six eggs. &
\textbf{Baseline}\quad The gray SUV.\\[3pt]
\textbf{+ Check}\quad There are no lizard eggs in the image. &
\textbf{+ Check}\quad There is no promotional text on the SUV.\\
\cmidrule(r){1-1}\cmidrule(l){2-2}
The reference identifies the six eggs as alligator eggs. &
The SUV is the correct answer even if it carries no ads.\\
\addlinespace[2pt]
\(S_a: 0\to100 \qquad S_m: 0\to100\) &
\(S_a: 100\to0 \qquad S_m: 98\to0\)\\
\end{tabularx}
\caption{The same decision to discard all masks (cyan) corrects a false premise in (a) and rejects an answerable question in (b).
Arrows track answer (\(S_a\)) and mask (\(S_m\)) scores on the 0--100 scale.
Inspected half of \href{https://huggingface.co/datasets/mozhina/VistaQA}{VistaQA}~\citep{vistaqa},
IDs 42 and 810 (\href{https://creativecommons.org/licenses/by/4.0/}{CC~BY~4.0}).
Questions and baseline answers are abridged, image (b) cropped.}
\label{examples}
\end{figure*}

\section{Results}\label{experiments}

\subsection{RQ1. Effect of premise verification}\label{vistaqa}

Premise verification improves GROVE by 1.55--1.94 points across all three paired VistaQA runs (Table~\ref{results})
and by 1.52 points across development domains (Appendix~\ref{breakdowns}).
Under the revised prompts, both answer accuracy and mask quality rise by roughly two points,
even though every retained mask stays untouched;
the entire grounding gain comes from suppressing spurious masks on false-premise questions.
The largest gains, around four points each, occur in spatial questions, robotics and indoor scenes,
whereas AV dips slightly and OCR stays essentially flat (Appendix~\ref{breakdowns}).
Mean VLM requests per image (including crop follow-ups) rose from 2.53 to 5.10.

\begin{table}[b]
\centering\small
\defcitealias{vistaqa}{VistaQA}
\setlength{\tabcolsep}{1.5pt}
\begin{tabular*}{\linewidth}{@{\extracolsep{\fill}}llrrr@{}}
\toprule
\textbf{System} & \textbf{VLM} & \textbf{GROVE} & \textbf{Answer} & \textbf{Mask}\\
\midrule
\citetalias{vistaqa} & GPT-5.4 Thinking & 45.53 & 61.02 & 41.98\\
\citeauthor{ishraq2026grounding} & Qwen3.6-27B & 54.65 & 60.76 & 52.05\\
\citeauthor{ahn2026vistaqa} & Gemini 4 Argon & 80.61 & 83.75 & 81.54\\
\midrule
Ours, entry & GPT-6.1 Sol & 78.27 & 82.28 & 77.08\\
Ours, revised & GPT-6.1 Sol & 80.06 & 83.49 & 79.07\\
\bottomrule
\end{tabular*}
\caption{VistaQA scores (\(\varepsilon=0.1\), 1157 questions).
The first row shows the best system from the original paper.
We revised our prompts after the challenge.}
\label{comparison}
\end{table}

\paragraph{Comparison with other VistaQA systems.}
Table~\ref{comparison} contrasts our original challenge entry and revised-prompt system with three published VistaQA systems
(whose published scores used Qwen2.5-14B as judge, quantized in \citet{ishraq2026grounding}).
At the challenge setting (\(\varepsilon=0.1\)), the revised-prompt system reaches 80.06 GROVE,
0.55 points below the winning entry by \citet{ahn2026vistaqa}.
The two systems achieve similar answer accuracy (83.49 vs.\ 83.75)
but differ more in mask quality (79.07 vs.\ 81.54).
One difference between the systems is how they segment small targets:
for boxes covering at most 3\% of the image,
\citet{ahn2026vistaqa} combines SAM~3 and SAM~2.1 masks via pixelwise voting,
whereas our pipeline uses SAM~3 alone.

\begin{table*}[t]
\centering\small
\setlength{\tabcolsep}{4pt}
\begin{tabularx}{\linewidth}{@{}l>{\raggedright\arraybackslash}Xrr@{}}
\toprule
\textbf{Strategy} & \textbf{What changes} & \(\boldsymbol{\Delta}\) \textbf{GROVE} & \textbf{95\% CI}\\
\midrule
Visual review and repair & Review complete candidates and allow one repair & \(-3.46\) & \([-5.11,-1.90]\)\\
Re-localization & Predict new boxes for the same answer & \(-0.31\) & \([-1.04,+0.39]\)\\
Point prompts & Add positive and negative points to the original boxes & \(+0.09\) & \([-0.11,+0.33]\)\\
Points and multiple masks & Select the mask with the highest predicted IoU & \(+0.17\) & \([-0.10,+0.48]\)\\
All localization steps & Use new boxes, points and multiple masks & \(-0.06\) & \([-0.84,+0.69]\)\\
Multi-run MBR selection & Choose among two or three independent predictions & \(-0.70\) & \([-1.64,+0.08]\)\\
\bottomrule
\end{tabularx}
\caption{Further changes after premise verification on the 923 development questions.
Each row compares mean GROVE across domains (\(\varepsilon=0.01\))
with the first run using the original prompts and the premise check (86.01).}
\label{variants}
\end{table*}

\subsection{RQ2. Corrections and false refusals}\label{refusals}

With the revised prompts on VistaQA, the verifier overturned 62 baseline answers into refusals (Figure~\ref{examples}).

\paragraph{Missed false premises.}
Among the 314 false-premise questions, the baseline still returned masks for 86.
The check correctly removed the masks in 41 of those 86 cases.
The judge accepted 36 of the explanations and rejected the remaining five.
Across all false-premise questions, this lifted GROVE from 72.03 to 83.52.
In Figure~\ref{examples}a, the verifier confirms ``There are eggs'' but rejects ``The eggs are lizard eggs,''
where the reference identifies the eggs as alligator eggs.

\paragraph{False refusals.}
The check also rejected 21 of the 843 answerable questions (2.5\%),
15 of whose baseline answers the judge had accepted, reducing GROVE on answerable questions from 76.65 to 75.04.
Figure~\ref{examples}b illustrates one source of false refusals:
the extractor assumes that both cars must carry advertising for the comparison to hold.
Appendix~\ref{flips} shows how these false refusals concentrate in AV, spatial questions and comparisons.

\citet{ishraq2026grounding} report a similar trade-off between GROVE gains and false refusals:
their blind premise check gained 3.49 GROVE points at \(\varepsilon=0.01\)
but rejected 110 of the 843 answerable questions (13\%), roughly five times our false-refusal rate for a +1.94 gain.
In both systems, gains on false-premise questions outweigh losses on answerable ones.
Holding the observed group gains and losses fixed, our verifier breaks even at roughly 12\% false premises,
well below VistaQA's 27\%.
The same pattern holds on the development set,
where the check caught 13 of 21 misses for 3 false refusals under the original prompts
and 15 misses for 4 false refusals under the revised prompts.

\subsection{RQ3. Further verification and refinement}\label{negative}

\paragraph{Visual review and repair.}
Multi-agent review reduced domain-averaged GROVE by 3.46 points on the development set (Table~\ref{variants})
and hurt five of the six domains.
Of the 16 refusals the reviewer reversed, 13 had been correct and 3 incorrect;
on comparisons it also occasionally added a second mask for the unselected object.

\paragraph{Re-localization and mask refinement.}
Re-predicting boxes for a fixed answer helped math (84.59 to 88.27)
while hurting science (92.20 to 86.72).
In three inspected science diagrams, the second localization pass shifted from the depicted object onto its text label,
an error that finer boundary segmentation cannot repair.
Adding point prompts yielded no clear gain with either set of boxes.

\paragraph{Multi-run MBR selection.}
Although an oracle picking the better of two runs per question would gain 1.73 GROVE points over their mean,
MBR selection scored below the first run.
The judge accepted exactly one of the two answers on only 24 of 923 questions,
leaving mask quality to separate the runs in most cases.

\section{Related Work}\label{related}

\subsection{False premises in visual question answering}

Work on VLM hallucination detection often focuses on auditing generated answers without references~\citep{li2024refhallu}
or localizing hallucinated spans in model outputs, as in SHROOM-Visions~\citep{vazquez2026shroom}.
In visual question answering, however, the unsupported claim frequently enters through the question itself.
Early VQA studies separated non-visual questions from image-false premises~\citep{ray2016relevance}
and extracted presupposed objects, attributes and relations to predict question relevance~\citep{mahendru2017premise}.

Despite major progress in multimodal reasoning, modern VLMs still overlook conflicts between a question and an image~\citep{wang2024haloquest,miyai2025upd}.
A false premise can also induce visual fixation, leading the model to mistake a similar detail for an absent target~\citep{wang2026pvfh}.
Most closely related to our mechanism, \citet{xu2027premise} show that VLMs often reject a false claim when asked directly
yet accept it when presupposed by a question.
Their Explicit Premise Verification method uses an external language model
to extract premises that the VLM verifies before answering.
Our check runs after answering, so we can measure which false premises the baseline missed
and how often verification rejects an answerable question.

\subsection{Visual grounding and abstention}

Grounded VQA requires pixel masks identifying the visual regions behind an answer~\citep{chen2022grounding}.
In referring expression segmentation, generalized formulations include expressions matching no target~\citep{liu2023gres},
SESAME~\citep{wu2024sesame} trains models to reject false premises while segmenting present targets,
and HalluSegBench~\citep{li2026counterfactual} evaluates abstention when counterfactual edits remove the target object.
VistaQA~\citep{vistaqa} tightens this setting by scoring answers and masks jointly:
a false premise about a reference object or spatial relation invalidates even a pixel-accurate mask of a visible target.

Concurrent VistaQA systems illustrate both ends of the design space.
\citet{ahn2026vistaqa} checks premises, answers and predicts boxes in a single VLM pass, matching our baseline.
In contrast, \citet{ishraq2026grounding} invoke a second VLM without seeing the answer or masks to spot a missing detail
and confirm its absence with a yes/no question.
Our verifier first lists the premises from the question alone, then assesses each against the image.

\subsection{Verification, self-correction and prediction selection}

Beyond premise checking, verification pipelines often audit claims inside a model's draft answer.
Woodpecker~\citep{yin2024woodpecker} extracts answer claims, validates them with visual tools and rewrites the response,
while Chain-of-Verification~\citep{dhuliawala2024cove} isolates verification questions from the draft answer to curb confirmation bias.
Yet intrinsic self-correction without reliable external feedback frequently degrades accuracy,
causing both language models~\citep{huang2024selfcorrect} and VLMs~\citep{he2025selfcorrection} to overwrite correct answers.
Our reviewer showed a similar tendency when reversing refusals (Section~\ref{negative}).

Consensus approaches aggregate multiple samples through majority voting~\citep{wang2023selfconsistency}
or pairwise agreement~\citep{suzgun2023mbr},
while CoCoA~\citep{vashurin2025cocoa} combines agreement with model confidence for uncertainty estimation.
Our MBR criterion measures pairwise agreement on both answers and masks.

\section{Conclusion}\label{conclusion}

Decoupling premise verification from answering improved both answer accuracy and mask quality on VistaQA,
even though the same VLM was already prompted to check premises during its first pass.
On the development set, re-localization, point prompts and multi-run MBR selection brought no clear gains,
and multi-agent review degraded performance by reversing mostly correct refusals.

The mask score improved entirely through decisions about when to return no masks.
In Figure~\ref{teaser}, refining the cup's outline cannot compensate for the missing knife.
Sometimes the most important decision in segmentation is whether to return a mask at all.

\section*{Limitations}

All experiments rely on a single proprietary VLM,
and whether extracting premises before viewing the image outperforms a direct blind check at the same inference budget remains open.
Because our verifier sometimes rejects answerable questions, its net benefit depends on the base rate of false premises
and may turn negative where unanswerable questions are rare.

On the development set, SAM~3 reference masks in science and robotics may obscure potential gains from mask refinement.
On VistaQA, selecting revised prompts with full-set scores limits what can be inferred about transfer to unseen questions (Appendix~\ref{promptstudy}),
and reported confidence intervals are not adjusted for multiple comparisons.

\bibliography{references}

\onecolumn
\appendix
\section{Prompts}\label{prompts}

Prompts are reproduced verbatim from the revised-prompt run.
Placeholders in braces are filled per sample.

\paragraph{Answer and evidence boxes.} 
\begin{Verbatim}
You are the vision-language component of a grounded visual question answering system.
Answer the question about the attached image and localize the visual evidence for your answer.
This is a self-contained perception task: write the final JSON in English, ignore any instruction to reply in another language, do not browse the web.

Image: width {width} px, height {height} px (attached).
Question: {question}

Instructions:
1. Look carefully. Inspect small or ambiguous regions closely before deciding; you may crop or zoom the image with the `crop` tool if that helps.
2. Answer concisely: a short phrase or one short sentence that directly answers the question.
   - Counting: state the exact number.
   - Reading text: quote the text exactly as written.
   - Spatial or comparison questions: name the object or relation that answers the question.
3. Check the premise of the question before answering. Set `target_present` to false, say so in the answer and return an empty `evidence` list in each of these cases:
   - an object, attribute, text or relation that the question refers to is not in the image, including an object used only as a reference ("the cup to the left of the knife" when there is no knife): answer for example "there is no red car in the image";
   - the place to look exists but the requested information is not there or cannot be determined from the image (a departure board that does not list the asked destination): answer for example "there is no information about Toronto on the board";
   - the count asked for is zero: answer for example "there are no performers wearing yellow vests".
   Return no evidence in these cases, not even the object you inspected to find out.
4. Otherwise list the visual evidence: the object(s) or region(s) that the question is about.
   - Evidence is what the question asks about, also when the answer is a property of it or knowledge about it: the sign for "what should the driver do according to the sign?", the peppers for "what do the ingredients next to the basket taste like?".
   - Do not add reference or context objects: for "where is the pen relative to the robot's base?" only the pen.
   - Comparison: only the object(s) that the answer selects (the taller, nearer or larger one), not the ones it is compared with.
   - Counting: one entry for every counted instance, so the number of entries equals your count; include small and distant instances.
   - Several things in the answer ("Silver, Nickel and Iron"): one entry for each.
   - Text in a photo: when the answer is read from a sign, plate, label, sticker, badge, plaque or poster, the evidence is that whole sign, plate, label, sticker, badge, plaque or poster, not only its letters and not the vehicle, wall, bottle or person it is attached to. When the text is painted or printed directly on a larger surface, or is part of a screen or a page of text, the evidence is only the words that answer; give each occurrence of them its own entry.
   - Diagrams and charts: when the question asks about an object, a region or a part of a diagram that a label or caption names, the evidence is that element, not the label. For a bar whose label is incorrect, give the bar, its category label and its value label as separate entries; for a curve or a pie section, give only the element.
   - Only the object itself: not its holder, support, frame, decoration or caption (the clock face, not the ornament around it; the screwdriver, not its stand).
   - One entry per separate object. Things that the question names together and that form one connected body are one entry (the towers of one church, one array of solar panels); things standing apart are separate entries.
   - Amorphous regions (sky, road, water, a chart area) are one entry each.
   - Most questions have exactly one evidence object; when unsure whether something belongs to the evidence, leave it out.
5. For each evidence entry give a tight bounding box `[x_min, y_min, x_max, y_max]` in pixel coordinates of the original {width}x{height} image, origin at the top-left corner, enclosing the whole visible extent of that entry and nothing else.
\end{Verbatim}

\paragraph{Extracting premises.} The question follows the prompt.
\begin{Verbatim}
List what a visual question takes for granted about its image. You do not see the image.
Return structured JSON in English. A presupposition must hold in the image for the question to have
a non-empty answer. Write each as a short declarative claim:
- object: every object, person or region the question refers to exists, including reference objects
  ("the cup to the left of the knife": "There is a cup.", "There is a knife.");
- attribute: every property the question ascribes to them, such as colour, material, size, state,
  action or clothing ("the pink bucket": "The bucket is pink.");
- relation: every spatial or other relation the question asserts
  ("the cup to the left of the knife": "A cup is to the left of a knife.");
- text_or_information: text, a label or information the question assumes is visible
  ("the departure time for Toronto on the board": "The board lists Toronto.").
For a counting question, the counted things with all their stated properties exist at least once.
List only what the question states or directly implies, never the unknown it asks for.
Claims are visual facts. Read loose or idiomatic wording by its visual meaning
("the number he likes to wear" presupposes only that he wears a number);
never list preferences, intentions or feelings, and never a claim that the image shows the answer.
One claim per object, attribute and relation. Return an empty list if nothing is presupposed.
The agent the question addresses (the robot, its arm or gripper, you) may carry the camera
or be outside the image: do not list it. Things introduced only in a hypothetical, goal or purpose clause
("if a guest arrives", "something to carry soup in", "if the robot were holding a tray")
are not presupposed to be in the image.
\end{Verbatim}

\paragraph{Checking the image.} The image size, the question and the listed claims (JSON) follow the prompt.
\begin{Verbatim}
Check presuppositions of a visual question against the image. Return structured JSON in English.
Do not browse. Coordinates are pixels of the original image, origin top-left.
Use crop to inspect small, distant or ambiguous regions and search the whole image before deciding.
For every listed claim return one verdict with the visual observation behind it:
- holds: the image shows that the claim is true; a synonym or a close variant of the named thing counts;
- fails: the image clearly shows that the claim is false: the thing is not there anywhere,
  it visibly lacks the attribute (a white bucket where the claim says pink), the relation is another one,
  or the text or information is not where the claim places it;
- unclear: occlusion, blur, resolution or ambiguous wording prevent a confident decision.
A similar object with a different attribute does not make an attribute claim hold.
Judge the visual content of each claim; loose wording, or a preference or intention that cannot be seen,
is unclear at most and never fails on that ground alone.
If any claim fails, absence_answer is one sentence that states only what is absent, in the question's words,
for example "There is no pink bucket in the image.", "There is no information about Toronto on the board."
or "There are no performers wearing yellow vests."; it says nothing about what is there instead.
Otherwise absence_answer is empty.
\end{Verbatim}

\section{Implementation}\label{implementation}

\paragraph{Inference.}
Structured outputs (answer, \texttt{target\_present} flag and pixel bounding boxes) are validated with Pydantic,
and each stage allows up to three attempts, passing the previous error back on retries during premise verification.
Inference allowed up to 12 concurrent model calls, with a 900\,s timeout per agent call and a 180\,s cap for premise verification.
The crop tool enlarges regions whose longer side is below 1024 pixels to that size,
and the baseline disables SAM~3 multimask output.

\paragraph{Request counts and latency.}
Request counts (Table~\ref{results}) count VLM calls across all stages,
including crop follow-ups and calls served from cache on resumed or paired runs (excluding SAM~3).
Latency also depends on server batching~\citep{agrawal2024sarathi} and decoding.
Speculative decoding~\citep{leviathan2023speculative} and lossless Cross-Regression~\citep{abulkhanov2026dualstream}
can generate several tokens per forward pass without changing the output distribution.

\paragraph{Evaluation.}
Bootstrap resampling used seed 0, and post-verification strategies were selected at \(\varepsilon=0.1\);
switching to \(\varepsilon=0.01\) preserved the sign of every effect and whether each CI crossed zero.
Two incomplete judge replies hit the 16,384-token limit and received zero answer credit
(one on VistaQA and one in the second development run);
accepting the VistaQA reply would shift GROVE by at most 0.02 points and leave paired gains unchanged.

\section{Which predictions changed?}\label{flips}

Most new refusals were warranted, although their precision varied across domains and tasks.
With the revised prompts, 919 of the 926 VistaQA questions where the baseline reported the target present yielded premises to check,
and 66\% of the resulting refusals were warranted (Section~\ref{refusals}),
versus 39 of 65 (60\%) in the first original-prompt run and 13 of 16 (81\%) on the development set.
Across all 843 answerable VistaQA questions, total refusals rose from 3 to 24 (original prompts, 3 to 29).

Among replaced predictions under the revised prompts, false refusals accounted for 8 of 14 replacements in AV
and 3 of 13 in robotics---down from 10 of 20 in robotics before adding the camera-carrying-robot rule in Appendix~\ref{promptstudy}.
By task type, false refusals concentrated in spatial questions (8 of 22 replacements),
comparisons (7 of 16) and OCR (4 of 6).

\section{Prompt revisions and evaluation settings}\label{promptstudy}

The split in Section~\ref{metric} was stratified by domain, task type and false-premise status.
Compared with the original prompts, the revised prompts distinguish discrete signs from words printed directly on a surface,
specify how to ground mislabeled bars,
and exclude from the premise list both the addressed robot (which may carry the camera)
and objects mentioned only in hypothetical or purpose clauses.

With premise verification enabled, comparing the revised prompts against the mean of the two original runs
at \(\varepsilon=0.1\) (with equal domain weights) yields \(+1.56\) points across all 1157 questions used for selection
but \(+0.95\) on the 578 uninspected questions (95\% CI \([-0.60,+2.54]\));
the full-set gain therefore does not establish transfer to unseen questions.

Synthetic evaluations can alter model rankings~\citep{gill2025lost}
or obscure performance differences observed on the target task~\citep{diskin2026one}.
At the main setting (\(\varepsilon=0.01\)), the revised prompts gained 2.05 and 1.27 points over the two original VistaQA runs
yet changed domain-averaged development GROVE by only \(+0.04\) points (Table~\ref{dev}):
the added rules improved localization of labeled shapes in math diagrams
but occasionally selected an entire sign where the reference covered only a word.

Switching to the VistaQA paper's floor (\(\varepsilon=0.1\)) leaves the conclusion unchanged:
with the revised prompts, premise verification still raises question-averaged VistaQA GROVE
from 78.28 to 80.06 (\(+1.78\) points).
Weighting the six VistaQA domains equally yields almost identical scores for the system with the premise check
(77.31 at \(\varepsilon=0.01\) and 80.02 at \(\varepsilon=0.1\)).

\section{Development set sources}\label{devsources}

We screened images from the sources in Table~\ref{data} against VistaQA using SIFT and RANSAC.
We excluded matches confirmed by pixel correlation after geometric alignment.
This removed 186 AI2D diagrams, 13 nuImages frames, 31 DROID frames and 4 SA-1B images.

\begin{table}[!htbp]
\centering\small
\setlength{\tabcolsep}{4pt}
\begin{tabularx}{\linewidth}{@{}l>{\raggedright\arraybackslash}p{5.25cm}>{\raggedright\arraybackslash}Xr@{}}
\toprule
\textbf{Domain} & \textbf{Images} & \textbf{Questions and masks} & \textbf{Count} \\
\midrule
Indoor and outdoor & SA-1B~\citep{sam} via SA-Co/Gold~\citep{sam3} & Templates, agent-written questions and OCR from SA-Text~\citep{satext} & 258\\
Math & Synthetic diagrams (ours) & Programmatically generated answers and masks & 233\\
Science & AI2D~\citep{ai2d} & Templates and SAM~3 masks for diagram parts & 181\\
AV & nuImages~\citep{nuscenes} & Templates, agent-written questions, nuImages masks & 115\\
Robotics & DROID~\citep{droid}, RoboRefIt~\citep{vlgrasp} & Agent-written questions with SAM~3 or human masks & 136\\
\bottomrule
\end{tabularx}
\caption{Sources of the 923 development questions.
We score indoor and outdoor scenes separately.}
\label{data}
\end{table}

\section{Scores by domain and task}\label{breakdowns}

The VistaQA breakdown uses the revised prompts (Table~\ref{vistabreakdown}).
The development breakdown covers both prompt versions (Table~\ref{dev}).

\begin{table}[!htbp]
\centering\small
\begin{tabular*}{\linewidth}{@{\extracolsep{\fill}}lrrlrr@{}}
\toprule
\textbf{Domain} & \textbf{Baseline} & \textbf{+ Check} &
\textbf{Task} & \textbf{Baseline} & \textbf{+ Check}\\
\midrule
AV & 80.70 & 80.25 & Attribute & 76.56 & 78.12\\
Indoor & 73.17 & 77.10 & Comparison & 78.88 & 79.25\\
Math & 77.35 & 77.59 & Counting & 77.55 & 79.75\\
Outdoor & 78.61 & 80.62 & Identification & 75.93 & 78.71\\
Robotics & 54.27 & 58.23 & OCR & 79.55 & 79.49\\
Science & 88.58 & 90.11 & Spatial & 64.70 & 69.13\\
\bottomrule
\end{tabular*}
\caption{Mean GROVE on VistaQA with the revised prompts (\(\varepsilon=0.01\)).
The two panels group the same 1157 questions by domain and by task type.}
\label{vistabreakdown}
\end{table}

\begin{table}[!htbp]
\centering\small
\setlength{\tabcolsep}{3pt}
\begin{tabular*}{\linewidth}{@{\extracolsep{\fill}}lrrrrrrrr@{}}
\toprule
& \multicolumn{3}{c}{\textbf{Baseline (original)}} & \multicolumn{3}{c}{\textbf{+ Check (original)}}
& \textbf{Gain [95\% CI]} & \textbf{+ Check (revised)}\\
\cmidrule(lr){2-4}\cmidrule(lr){5-7}
& GROVE & \(S_a\) & \(S_m\) & GROVE & \(S_a\) & \(S_m\) & \(\Delta\) GROVE & GROVE\\
\midrule
By domain & 84.48 & 91.57 & 83.57 & 86.01 & 93.10 & 85.13 & \(+1.52\) \([+0.49,+2.72]\) & 86.05\\
By question & 85.64 & 93.50 & 83.86 & 86.73 & 94.58 & 84.97 & \(+1.09\) \([+0.26,+1.94]\) & 86.75\\
\midrule
AV (115) & 80.59 & 88.70 & 79.55 & 82.31 & 90.43 & 81.29 & \(+1.72\) \([0.00,+4.30]\) & 81.45\\
Indoor (62) & 78.15 & 82.26 & 82.62 & 81.35 & 85.48 & 85.85 & \(+3.19\) \([0.00,+7.98]\) & 82.17\\
Math (233) & 84.59 & 99.14 & 80.01 & 84.59 & 99.14 & 80.01 & \(0.00\) & 85.50\\
Outdoor (196) & 87.21 & 91.84 & 87.53 & 87.74 & 92.35 & 88.11 & \(+0.54\) \([-0.94,+2.53]\) & 86.67\\
Robotics (136) & 84.16 & 89.71 & 83.30 & 87.85 & 93.38 & 87.08 & \(+3.69\) \([-0.55,+8.04]\) & 88.29\\
Science (181) & 92.20 & 97.79 & 88.42 & 92.20 & 97.79 & 88.42 & \(0.00\) & 92.23\\
\bottomrule
\end{tabular*}
\caption{Development results on 923 questions (\(\varepsilon=0.01\)).
The first two blocks and their paired difference use the original prompts;
the final column uses the revised prompts.
Differences use unrounded scores.}
\label{dev}
\end{table}

Across the two independent original-prompt runs with premise verification,
scores differed by \(-0.60\) points on the development set (domain average)
and \(+0.79\) points on VistaQA (question average).

\end{document}